\documentclass[lettersize,journal]{IEEEtran}
\usepackage{amsmath,amsfonts}
\usepackage{algorithmic}
\usepackage{algorithm}
\usepackage{array}
\usepackage[caption=false,font=normalsize,labelfont=sf,textfont=sf]{subfig}
\usepackage{textcomp}
\usepackage{stfloats}
\usepackage{url}
\usepackage{verbatim}
\usepackage{graphicx}
\usepackage{booktabs}
\usepackage{cite}
\usepackage{balance}
\begin{document}

\title{Modeling Direction-Conditioned Human Reaching Prediction for Object Handover}

\author{Muhammad Akmal Mohammed Zaffir,~\IEEEmembership{Student~Member,~IEEE,} Sumitaka Honji, \IEEEmembership{Member,~IEEE,} and Takahiro Wada,~\IEEEmembership{Member,~IEEE}%
\thanks{This work has been submitted to the IEEE for possible publication. Copyright may be transferred without notice, after which this version may no longer be accessible.}%
\thanks{This work was supported by JST SPRING, Grant Number JPMJSP2140.}%
\thanks{M. A. M. Zaffir, S. Honji, and T. Wada are with the Division of Information Science, Nara Institute of Science and Technology, Ikoma, Nara 630-0192, Japan (e-mail: muhammad.akmal\_bin.mb5@is.naist.jp).}%
\thanks{Manuscript received MONTH DAY, YEAR; revised MONTH DAY, YEAR.}}%

\markboth{IEEE Transactions on Human-Machine Systems}%
{M. A. M. Zaffir~\MakeLowercase{\textit{et al.}}: Direction-Conditioned Human Arm Trajectory Prediction}


\maketitle

\begin{abstract}
In human-robot object handover, the robot must anticipate the human's reaching motion to coordinate proactively. Existing prediction methods require a known target position, partial motion observation, or large training datasets, limiting their use when the endpoint is unknown and data is scarce. This paper proposes a physics-based model that predicts joint-level reaching trajectories conditioned solely on the early reaching direction, without endpoint knowledge and with only five demonstrations for calibration. The model combines a scalar-speed Dynamic Movement Primitive that learns individual speed-profile shapes and an optimal controller grounded in cost-benefit trade-off theory whose position-dependent reward is replaced with a direction-dependent benefit term and augmented with a phase-gated pacing cost. Evaluated on 202 trials from nine participants performing haptic-directed reaches across varied directions, the model achieved a wrist RMSE of 0.066~m, endpoint error of 0.105~m, and speed-profile correlation of 0.92, reducing endpoint error by 45.9\% and wrist RMSE by 41.1\% against a minimum jerk baseline with identical data requirements. The prediction latency and accuracy are compatible with real-time handover coordination.
\end{abstract}


\section{Introduction}
\IEEEPARstart{I}{n} human-robot collaboration, object handover requires the robot to anticipate its partner's reaching motion rather than react to it~\cite{Ortenzi2021ObjectHandovers, Li2023ProactiveHRC}. Without proactive coordination, the human must wait for the robot to respond~\cite{Hoffman2019Fluency}--harmless once, but frustrating in repetition. Moreover, human reaching is fast and failing to anticipate the arm trajectory risks collision or missed handover timing~\cite{Unhelkar2018HumanAware, Maeda2017ProMP}. Therefore, predicting the human reach trajectory is important for a fluent handover.

Many methods have been proposed for reach trajectory prediction. Classic motor control models such as minimum jerk~\cite{flash1985coordination} and minimum torque-change~\cite{uno1989formation} generate trajectories between specified start and end positions. Furthermore, observation-based approaches predict future trajectories from partial motion such as Mainprice et al.\ learn a cost function via inverse optimal control and predict subsequent motion by optimizing that cost~\cite{mainprice2013human, Mainprice2015Predicting, mainprice2016goal}, Luo et al.\ update a Gaussian mixture prior from observed motion~\cite{luo2018unsupervised}, and Lockwood et al.\ and Lang et al.\ use Gaussian Process regression to predict handover trajectories and classify handover types from early hand motion~\cite{Lockwood2023GP, Lang2017Handover}, respectively.

These methods share two limitations. First, they predict only hand trajectories in Cartesian space. If a robot is to operate in close proximity during handover, it must also account for the trajectories of intermediate joints (i.e., shoulder, elbow, wrist) and their connecting limbs. Studies that do address joint-level motion focus on collision avoidance~\cite{Safeea2019Collision, Murugesan2025DigitalTwin}, whereas handover additionally requires the robot to approach closely for object transfer. Second, existing approaches rely on \textit{position} as input. The classic models require a target position~\cite{flash1985coordination, uno1989formation}, and the regressors require partially observed positions~\cite{mainprice2016goal, Lockwood2023GP, Lang2017Handover}. However, in a handover scenario, the target position is not available in advance, as it emerges from the interaction itself, and position-based regressors must observe enough of the unfolding trajectory to extrapolate the remainder, consuming time the robot needs to plan its response. 

Reaching \textit{direction} offers a more practical alternative. Because human hand paths are approximately straight~\cite{morasso1981spatial}, the direction of
the initial displacement from the starting hand position is representative of the entire reach and can be estimated within the first few centimeters of motion. The endpoint, by contrast, depends on reach distance, which only becomes apparent as the speed profile unfolds. Combined with a physics-based controller, this single
directional input is sufficient to generate the full joint trajectory without knowing the endpoint. To our knowledge, no study has proposed a human reach prediction model that produces joint-level trajectories conditioned on reaching direction.

We address this gap with a physics-based prediction model grounded in the cost-benefit trade-off (CBT) theory~\cite{trommershauser2003statistical, peternel2017unifying}, which hypothesizes that reaching structure (i.e., curvature, speed profile, and stopping point) is largely determined by biomechanical constraints optimized under an effort-reward trade-off. Then, to capture individual movement style, a Dynamic Movement Primitive (DMP) trained on a few demonstration sets provides a person-specific speed reference, removing the need for large training datasets. The model is formulated as an optimal control problem that balances three objectives: (a)~maximizing trajectory alignment with the cued direction, (b)~minimizing control effort, and (c)~matching the reaching pace to the learned primitive. Given only a direction vector, the model outputs predicted joint states over the reaching duration without having to know the endpoint.

We evaluate the model on data from nine participants performing directed reaching movements. We first validate the model's structural ceiling~(C1), then assess its predictive performance with estimated pacing parameters~(C2), and finally compare it against a minimum jerk trajectory baseline~\cite{flash1985coordination}.

The contributions of this paper are:
\begin{enumerate}
    \item A reach trajectory prediction model conditioned on direction that requires only five demonstrations for calibration.
    \item A reformulation of the CBT cost function that replaces the position-dependent task reward with a direction-dependent benefit term.
    \item A phase-gated pacing cost that couples the motor control objective with a learned primitive, bridging principled biomechanics with data-driven movement dynamics.
\end{enumerate}

\section{Theoretical Foundations}
\label{sec:foundation}
\subsection{Cost-Benefit Trade-Off in Human Motor Control}
\label{sec:cbt}
A growing body of work frames motor planning as an economic decision in which the central nervous system trades the benefit of task completion against the cost of motor effort. Trommersh\"{a}user et al. (2003) demonstrated that humans optimize rapid pointing movements by maximizing expected gain under motor variability, applying statistical decision theory to motor control~\cite{trommershauser2003statistical}. Shadmehr et al.\ (2016) showed that the brain represents muscular effort as a cost that discounts reward, governing movement vigor--faster movements yield earlier reward but at higher energetic cost~\cite{shadmehr2016representation}.
Peternel et al.\ (2017) unified this principle with the speed--accuracy trade-off (Fitts's law~\cite{fitts1954information}) into a single expected-utility model that maximizes target reward minus muscular cost while accounting for signal-dependent noise~\cite{peternel2017unifying}, explaining both why movements slow for smaller targets and accelerate for more rewarding ones. Recently, Haninger and Peternel (2025) extended this framework to human-robot collaboration, showing that the cost-benefit objective can be cast as a numerical trajectory optimization in which the human trajectory minimizes task-completion reward against joint-torque effort and is used by the robot to predict and coordinate with human motion~\cite{haninger2025planning}.

The proposed model builds on this formulation. The key adaptations are a direction-dependent benefit term that rewards movement along the reaching direction, and a DMP-coupled pacing cost that enforces a
person-specific speed profile (Section~\ref{sec:oc}).

\subsection{Dynamic Movement Primitives}
\label{sec:dmp}
A physics-based motor control model generates optimal trajectories but does not account for individual movement style. However, Atkeson and Hollerbach (1985) observed that the bell-shaped speed profile of hand
reaching, when normalized for amplitude and duration, is approximately invariant across reaching distances~\cite{atkeson1985kinematic}, a regularity later explained theoretically by Flash and
Hogan (1985)~\cite{flash1985coordination}. This invariance suggests that the speed profile can serve as a compact, person-specific reference that captures reaching style.

We encode this reference using Dynamic Movement Primitives (DMPs)~\cite{ijspeert2013dynamical}, which represent movements as stable nonlinear dynamical systems with a learned forcing function. In
the standard formulation, a second-order spring-damper system is driven toward a goal position, with the forcing term shaping the trajectory to match a demonstration. DMPs generalize to new goals by rescaling the attractor landscape and to new durations by rescaling the canonical system. Since the target primitive here is the speed profile rather than a position trajectory, we use a scalar-speed DMP (damping only) that learns only the speed profile shape, decoupling temporal structure from the spatial path. This formulation can be trained from a few selected demonstrations. Further details are provided in Section~\ref{sec:speed dmp}.

\subsection{Anthropometric Arm Model}
\label{sec:arm model background}
Modeling the human upper limb as a multi-link rigid-body chain governed by Lagrangian dynamics is well established in biomechanics and motor control~\cite{winter2009biomechanics, Hollerbach1982Dynamic}. Segment
masses, centers of mass, and radii of gyration are commonly parameterized as fixed proportions of total body mass and segment length using anthropometric tables~\cite{winter2009biomechanics}, avoiding the need for per-participant medical imaging. For reaching tasks, reduced degree-of-freedom models are frequently adopted, as distal joints contribute minimally to hand displacement during gross reaching~\cite{lacquaniti1982coordination}. The specific 5-DOF formulation and its linearization are detailed in Section~\ref{sec:plant}.

\section{Proposed Method}
\label{sec:proposal}
\begin{figure*}[ht]
    \centering
    \includegraphics[width=\linewidth]{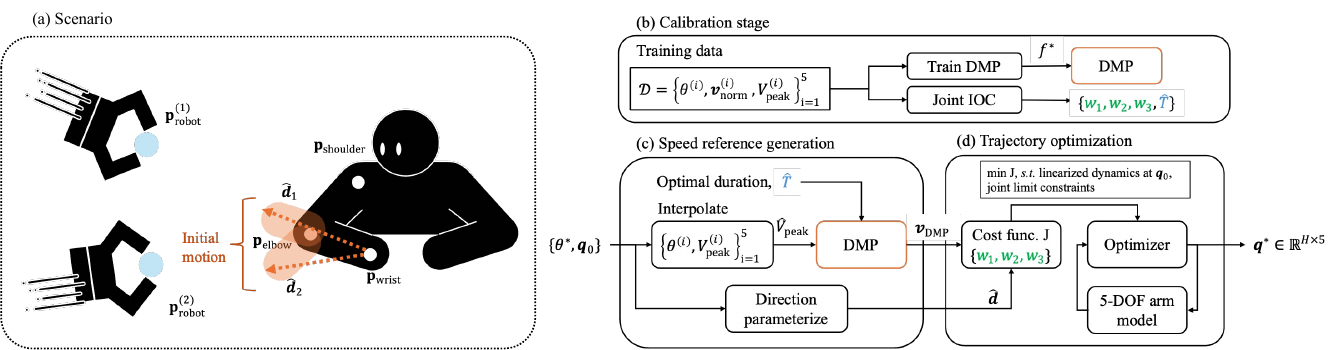}
    \caption{Overview of scenario and proposed model. (a) Target scenario: robot handover can come from any direction. The direction $\hat{\mathbf{d}}$ used for model input can be derived from the initial reaching motion. (b) Calibration stage: the DMP forcing function is trained, and the cost function weight coefficients {$w_1, w_3$} (with $w_2$ fixed) and reaching duration $\hat{T}$ are optimized. (c) Speed reference generation: given a new direction $\theta^*$ and initial state $\mathbf{q}_0$, the speed reference $v_\mathrm{DMP}$ is generated and scaled on $\hat{T}$ and interpolated speed amplitude $\hat{V}_\mathrm{peak}$. Direction $\theta$ is converted to $\hat{\mathbf{d}}$. (d) Trajectory optimization: Optimize the trajectory that minimizes the cost function $J$ (with optimal weights coef. {$w_1, w_2, w_3$}) subject to linearized dynamics and joint kinematics constraints.}
    \label{fig:model design}
\end{figure*}
\subsection{Scenario (Fig.~\ref{fig:model design}a)}
The proposed model is intended as a predictor for the robot to anticipate human reaching behavior during object handover, where the robot can come from various directions. In this context, we assume that the following information is available during interaction. Let $\mathbf{p}\in\mathbb{R}^3$ be the position in the Cartesian frame. The person's initial arm joint positions $\mathbf{p}_\mathrm{shoulder},\ \mathbf{p}_\mathrm{elbow},\ \mathbf{p}_\mathrm{wrist}$, measured from a depth camera, and the reaching direction, defined as a unit vector $\hat{\mathbf{d}}$ in the local wrist joint frame of the initial arm posture, derived from early motion once the person detects the approaching robot. Given these inputs, the model predicts the full joint-state trajectory of the reaching arm over the estimated duration.

\subsection{Framework Overview (Fig.~\ref{fig:model design})}
The proposed method consists of three stages. In the \textit{calibration stage} (Fig.~\ref{fig:model design}b), few reaching demonstrations across different directions are used to train a speed-profile primitive via a scalar DMP, optimize the cost-function weights, and fit a duration and speed-amplitude model. This stage is performed once per person.

In the \textit{speed reference generation stage} (Fig.~\ref{fig:model design}c), a new reaching direction is given as input, and the calibrated models estimate the reaching duration and speed amplitude, producing a scaled speed reference profile.

In the \textit{trajectory optimization stage} (Fig.~\ref{fig:model design}d), an optimal control problem minimizes the CBT-based cost function over the arm's joint space, subject to the initial posture, linearized dynamics, and joint
limits. The output is the predicted joint-state trajectory, from which wrist and elbow Cartesian trajectories are computed via forward kinematics.
The following subsections detail each component.

\subsection{Arm Model}
\label{sec:plant}
Following the modeling approach mentioned in Section~\ref{sec:arm model background}, the upper limb is represented as a 5-DOF, 3-link spatial kinematic chain. The joints are the shoulder (3-DOF: Z-X-Y Euler sequence), elbow (1-DOF: flexion/extension about the X axis), and forearm (1-DOF: pronation/supination about the Z axis). Wrist flexion/extension and radial/ulnar deviation are excluded as they contribute minimally to hand displacement during reaching~\cite{lacquaniti1982coordination}. The state vector is $\mathbf{x} = [\mathbf{q}^\top, \dot{\mathbf{q}}^\top]^\top \in \mathbb{R}^{10}$, with joint torque $\boldsymbol{\tau} \in \mathbb{R}^5$ as the control input.

Segment masses are computed as fixed fractions of total body mass $m_{\mathrm{body}}$ following Winter's (2009) proportional model~\cite{winter2009biomechanics} (upper arm: 2.8\%, forearm: 1.6\%, hand: 0.6\%), and centers of mass and radii of gyration are expressed as fractions of each segment's length from the same model. Segment lengths $l_1$ (upper arm) and $l_2$ (forearm) are calibrated from the recorded data at the initial frame of each trial, where $l_1 = \|\mathbf{p}_{\mathrm{elbow}} - \mathbf{p}_{\mathrm{shoulder}}\|$ and $l_2 = \|\mathbf{p}_{\mathrm{wrist}} - \mathbf{p}_{\mathrm{elbow}}\|$ are measured from the 3D joint positions. 

The dynamics follow the Lagrangian equation of motion:

\begin{equation}
    M(\mathbf{q})\ddot{\mathbf{q}} + 
    \bigl(C(\mathbf{q}, \dot{\mathbf{q}}) + D\bigr)
    \dot{\mathbf{q}} + \mathbf{g}(\mathbf{q}) = \boldsymbol{\tau}
\end{equation}
where $M(\mathbf{q}) \in \mathbb{R}^{5 \times 5}$ is the mass matrix, $C(\mathbf{q}, \dot{\mathbf{q}})$ represents the Coriolis and centrifugal terms, $D \in \mathbb{R}^{5 \times 5}$ is a diagonal joint viscous friction matrix with entries scaled by each joint's moment of inertia, and $\mathbf{g}(\mathbf{q})$ is the gravity vector. Linearizing at the initial rest state $(\mathbf{q}_0, \dot{\mathbf{q}} = \mathbf{0})$ fixes $M$ and eliminates $C$, which is linear in $\dot{\mathbf{q}}$. The gravity term is neglected to maintain the constant-coefficient linear structure, as $\mathbf{g}(\mathbf{q})$ varies with configuration. The linearized dynamics become:

\begin{equation}
    M(\mathbf{q}_0)\ddot{\mathbf{q}} + D\dot{\mathbf{q}} = 
    \boldsymbol{\tau}
\end{equation}       

\subsection{Scalar Speed DMP}
\label{sec:speed dmp}
As mentioned in Section~\ref{sec:dmp}, a scalar speed DMP captures the temporal structure of reaching movements by learning only the wrist speed profile $v(t) = \|\dot{\mathbf{x}}_\mathrm{wrist}(t)\|$. Encoding speed allows a single learned profile to generalize across the range of direction inputs.
 
The DMP consists of a canonical system providing a monotonically decaying phase variable:
 
\begin{equation}
    \dot{x} = -\alpha_x x, \quad x(0) = 1
\end{equation}
and a first-order transformation system:
 
\begin{equation}
    \dot{v}_\mathrm{DMP} = -\alpha v_\mathrm{DMP} + f(x)
\end{equation}
 
\begin{equation*}
    f(x) = \frac{\sum_{i=1}^{N_b} \omega_i \psi_i(x) \cdot x}
                {\sum_{i=1}^{N_b} \psi_i(x)}, 
    \quad 
    \psi_i(x) = \exp\!\left(-h_i(x - c_i)^2\right)
\end{equation*}
where $f(x)$ is a nonlinear forcing function parameterized by $N_b = 20$ Gaussian basis functions with centers $c_i$ and widths $h_i$. The damping coefficient $\alpha$ ensures $v \to 0$ as $f(x) \to 0$ with the decay of the phase variable, producing the deceleration phase of the bell-shaped profile without requiring an explicit goal attractor.
 
The weights $\{\omega_i\}$ are learned by Locally Weighted Regression (LWR) from the average speed profile of five demonstrations, chosen to span a wide range of reaching directions to ensure the learned shape reflects a direction-general speed profile. At prediction time, the DMP reproduces the speed profile with reach duration $\hat{T}$ and speed amplitude $\hat{V}_\mathrm{peak}$ through temporal and amplitude scaling, respectively. $\hat{T}$ is optimized jointly with the cost function weights (Section~\ref{sec:weight_opt}), while $\hat{V}_\mathrm{peak}$
is obtained via piecewise linear interpolation from the direction--$V_\mathrm{peak}$ pairs of the five demonstration trials.
 
One might ask why not simply scale a raw averaged speed profile. The DMP's structural advantage is that its canonical system produces a phase variable $x(t)\in[1,0]$ that also gates the discount factor of the directional compliance term (Section~\ref{sec:opt}), ensuring temporal coupling between the speed reference and the gating signal by construction. A raw profile would require a separately constructed gating signal, introducing a free parameter that must be independently justified.

\subsection{Optimal Control Formulation}
\label{sec:oc}
The reaching trajectory is generated by solving a single open-loop optimal control problem over the arm's joint space across a prediction horizon of $H$ timesteps. Following the cost-benefit
trade-off framework (Section~\ref{sec:cbt}), the cost function balances a directional benefit against motor effort, with two modifications to the standard formulation. First, the position-dependent task reward is replaced with a direction-dependent compliance term that rewards velocity aligned with the reaching direction, removing the need for endpoint knowledge. Second, a pacing cost couples the optimization to the learned DMP speed reference.
 
\subsubsection{Direction Parameterization}
\label{sec:direction param}
Reaching direction is cued by a wrist-worn vibrotactile device (Section~\ref{sec:apparatus}) that stimulates a location around the forearm circumference. The direction is therefore parameterized as a single angle $\theta$ in the local wrist joint frame of the initial arm configuration:
\begin{equation}
    \hat{\mathbf{d}} = R_\mathrm{wrist}(\mathbf{q}_0) [\cos\theta,\; \sin\theta,\; 0]^\top
\end{equation}
where $R_\mathrm{wrist}(\mathbf{q}_0)$ is the rotation matrix of the wrist joint frame at the initial state. The angle $\theta$ sweeps around the cross-section of the forearm, perpendicular to the hand segment. Setting the z-component to zero restricts the reaching direction to this plane. In a real handover scenario, the direction should be directly derived from the initial reaching motion. 

\subsubsection{Discretization}
The linearized dynamics are written in state-space form as $\dot{\mathbf{x}} = A\mathbf{x} + B\boldsymbol{\tau}$, where $\mathbf{x} = [\mathbf{q}^\top, \dot{\mathbf{q}}^\top]^\top$,

\begin{equation}
    A = \begin{bmatrix} 0 & I \\ 0 & -M(\mathbf{q}_0)^{-1}D
    \end{bmatrix}, \quad
    B = \begin{bmatrix} 0 \\ M(\mathbf{q}_0)^{-1} \end{bmatrix}
\end{equation}

These are discretized using an implicit Euler scheme. The discrete state transition is:

\begin{equation}
    \mathbf{x}_{k+1} = F\mathbf{x}_k + G\boldsymbol{\tau}_k
\end{equation}
where $F = (I - hA)^{-1}$ and $G = hFB$, with $h$ denoting the timestep.
 
\subsubsection{Optimization Formulation}
\label{sec:opt}

The optimizer minimizes the following objective over $H$ timesteps:

\begin{multline}
    J = \sum_{k=0}^{H-1} \Biggl[
    \underbrace{- w_1 x_k^{\mathrm{phase}} \cdot
    \frac{\dot{\mathbf{p}}_{\mathrm{wrist},k} \hat{\mathbf{d}}}{D_{\mathrm{norm}}}}_{\text{direction compliance}}
    + \underbrace{w_2  \boldsymbol{\tau}_k^\top W_\tau \boldsymbol{\tau}_k}_{\text{effort cost}} \\
    + \underbrace{w_3
    \frac{\bigl(\|\dot{\mathbf{p}}_{\mathrm{wrist},k}\| - v_{\mathrm{DMP},k}\bigr)^2}
    {V_{\mathrm{peak}}^2}}_{\text{pacing cost}}
    \Biggr]
    \label{eq:objective}
\end{multline}

The first term computes the inner product of the wrist velocity $\dot{\mathbf{x}}_{\mathrm{wrist}}$ with the unit target direction $\hat{\mathbf{d}}$, normalized by $D_{\mathrm{norm}}$. The DMP phase variable $x_k^\mathrm{phase}$ acts as a discount factor; as cumulative effort cost grows, the phase decays $1\to0$, progressively devaluing the directional benefit until it no longer justifies further effort, allowing the arm to decelerate naturally. The second term is a weighted quadratic torque penalty, where $W_\tau=\mathrm{diag}(1/\tau_{\max, i}^2)$ normalizes each joint's contribution by its maximum voluntary torque $\tau_{\max}=[80,80,60,50,10]$~Nm for the shoulder (Z, X, Y), elbow, and wrist joints, respectively~\cite{Holzbaur2007Moment, Delp1996Wrist}, preventing high-torque joints from dominating the cost. The third term penalizes deviation of the wrist speed $\|\dot{\mathbf{x}}_{\mathrm{wrist}}\|$ from the DMP speed reference $v_{\mathrm{DMP}}$, normalized by $V_{\mathrm{peak}}^2$, enforcing the characteristic bell-shaped speed profile of human reaching. $D_\mathrm{norm}$ and $V_\mathrm{peak}$ are the mean endpoint displacement and mean peak speed of the demonstrations, respectively. All three terms are dimensionless by construction.

The optimization is subject to linearized dynamics equality constraints, joint angular position and velocity limits, and an ellipsoidal torso exclusion zone applied to the elbow and wrist positions to prevent
self-collision. The ellipsoid semi-axes are estimated from the shoulder width and anterior-posterior depth measured from the recorded data.
 
\subsubsection{Weight Optimization}
\label{sec:weight_opt}
The cost weights $w_1,w_3$ are determined per participant from the five demonstrations. Since only the weight ratios affect the solution, $w_2 = 1.0$ is fixed. The remaining weights are optimized using Nelder-Mead~\cite{Nelder1965Simplex} by minimizing the combined wrist position error, elbow position error, and speed error against ground-truth trajectories:
 
\begin{equation}
    \begin{split}
        \mathcal{L}(w_1, w_3, \hat{T}) = \frac{1}{|\mathcal{D}|}\sum_{t\in\mathcal{D}}
        \bigl[ &\mathrm{MSE}_{\mathrm{wrist}}^{(t)} +
        \mathrm{MSE}_{\mathrm{elbow}}^{(t)} +\\
               &\mathrm{MSE}_{\mathrm{speed}}^{(t)} +
               \mathrm{E}_{\mathrm{endpoint}}^{(t)} \bigr]
    \end{split}
\end{equation}
where $\mathcal{D}$ is the set of training trials, $\mathrm{MSE}$ denotes mean squared error over the trajectory, and $\mathrm{E}_\mathrm{endpoint}$ is the Euclidean error at the final timestep. The duration parameter $\hat{T}$ is optimized jointly.

\subsection{Minimum Jerk Trajectory Baseline}
The minimum jerk trajectory (MJT) model~\cite{flash1985coordination} serves as a baseline, since it is one of few models whose endpoint can be derived from direction without requiring a target position or large training set. The MJT is defined as:
\begin{equation}
    \mathbf{p}(\tau) = \mathbf{p}_0 + (\mathbf{p}_f - \mathbf{p}_0)
    \left(10\tau^3 - 15\tau^4 + 6\tau^5\right)
\end{equation}
where $\tau = t/\hat{T}$. The endpoint is $\mathbf{p}_f = \mathbf{p}_0 + D_\mathrm{est.}\hat{\mathbf{d}}$, with reaching distance derived from the peak velocity of the fifth-order polynomial ($V_\mathrm{peak} = 1.875\, D_\mathrm{est.}/T_\mathrm{reach}$ at $\tau=0.5$):
\begin{equation}
    D_\mathrm{est.} = \frac{\hat{V}_\mathrm{peak} \cdot \hat{T}}{1.875}
\end{equation}

Wrist and elbow positions are then obtained via inverse kinematics from the initial joint configuration. The MJT receives the same directional input and estimated parameters ($\hat{T}$, $\hat{V}_\mathrm{peak}$) as C2.

\section{Experimental Setup}
\label{sec:exp setup}
\subsection{Participants}
Ten participants (6 male: MP1--MP6; 4 female: FP1--FP4) with a mean age of 29.3$\pm$2.63 years old had participated in the study. All were right-handed adults with no reported musculoskeletal conditions. The study was approved by the Nara Institute of Science and Technology ethics board (ID 2025-I-35), and written informed consent was obtained from each participant. Body height and mass were recorded for anthropometric model parameterization. Participant MP1 was excluded from the analysis due to the depth data not being recorded throughout the whole session, leaving 9 participants (5 male, 4 female).

\subsection{Apparatus}
\label{sec:apparatus}
\begin{figure}[t]
    \centering
    \includegraphics[width=\linewidth]{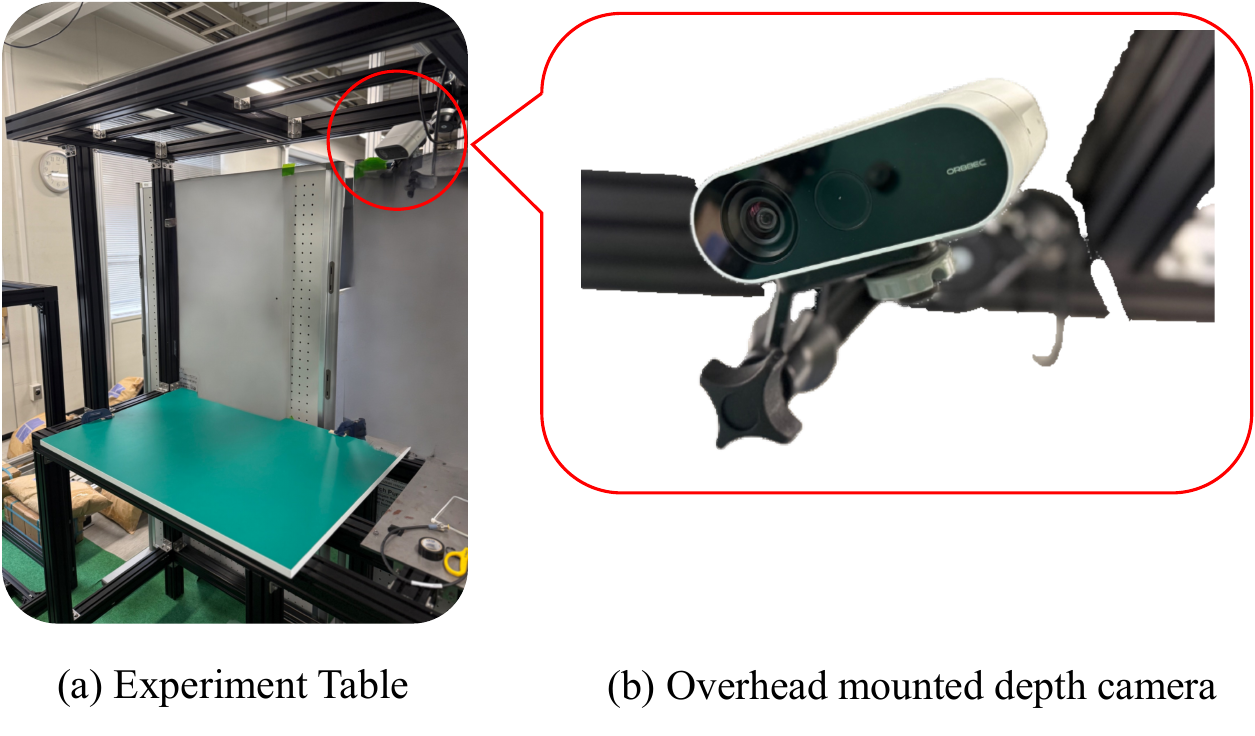}
    \caption{Environment setup. (a) Experiment table. (b) Overhead-mounted depth camera (Orbbec Femto Bolt RGB-D camera). The view from the camera can be observed in Fig.~\ref{fig:protocol}.}
    \label{fig:exp setup}
\end{figure}
Fig.~\ref{fig:exp setup} presents the experiment environment setups. Reaching movements were recorded using an overhead-mounted Orbbec Femto Bolt RGB-D camera ($1280\times720$ resolution, \~30~Hz, $dt\approx0.033$~s) (Fig. \ref{fig:exp setup}b). The camera measures RGB pixels and depth. 

\begin{figure}[t]
    \centering
    \includegraphics[width=0.8\linewidth]{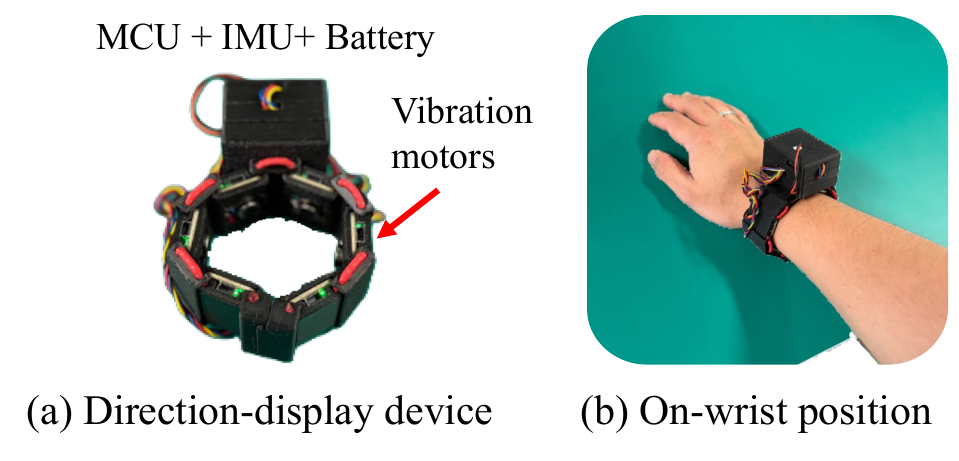}
    \caption{Wrist-worn vibrotactile device. This device was used only for the purpose of instructing participants on the reaching direction. (a) The device is embedded with an MCU (ESP32), an IMU sensor (BNO055), and a battery. The device consists of six actuators spatially distributed across the arm circumference. Each actuator produces a pulsating vibration on the skin surface. (b) The device is worn on the right wrist.}
    \label{fig:device}
\end{figure}

To test whether the model generalizes to different reaching directions, we need to vary the direction independently of the robot's position. A wrist-worn vibrotactile device with six spatially distributed actuators (Fig.~\ref{fig:device}a) cues the reaching direction by stimulating the corresponding skin location~\cite{zaffir2024presentation} (Fig.~\ref{fig:device}b), decoupling direction from robot placement and enabling dense, repeatable sampling without reconfiguring the physical setup. An embedded IMU provides pitch angle data for initial wrist joint angle calibration.

\subsection{Protocol}
Each participant performed 30 reaching trials. On each trial, a vibrotactile cue indicated the reaching direction on the forearm cross-section plane. The 30 cue directions spanned approximately $31^\circ$ to $157^\circ$, providing coverage across a wide range of the reachable workspace. The same 30 cue directions were presented to all participants. The cue angle was adjusted by the participant's resting wrist pitch (measured by IMU), so that the effective reaching direction accounted for the forearm's resting orientation.

For each trial:
\begin{figure}[t]
    \centering
    \includegraphics[width=\linewidth]{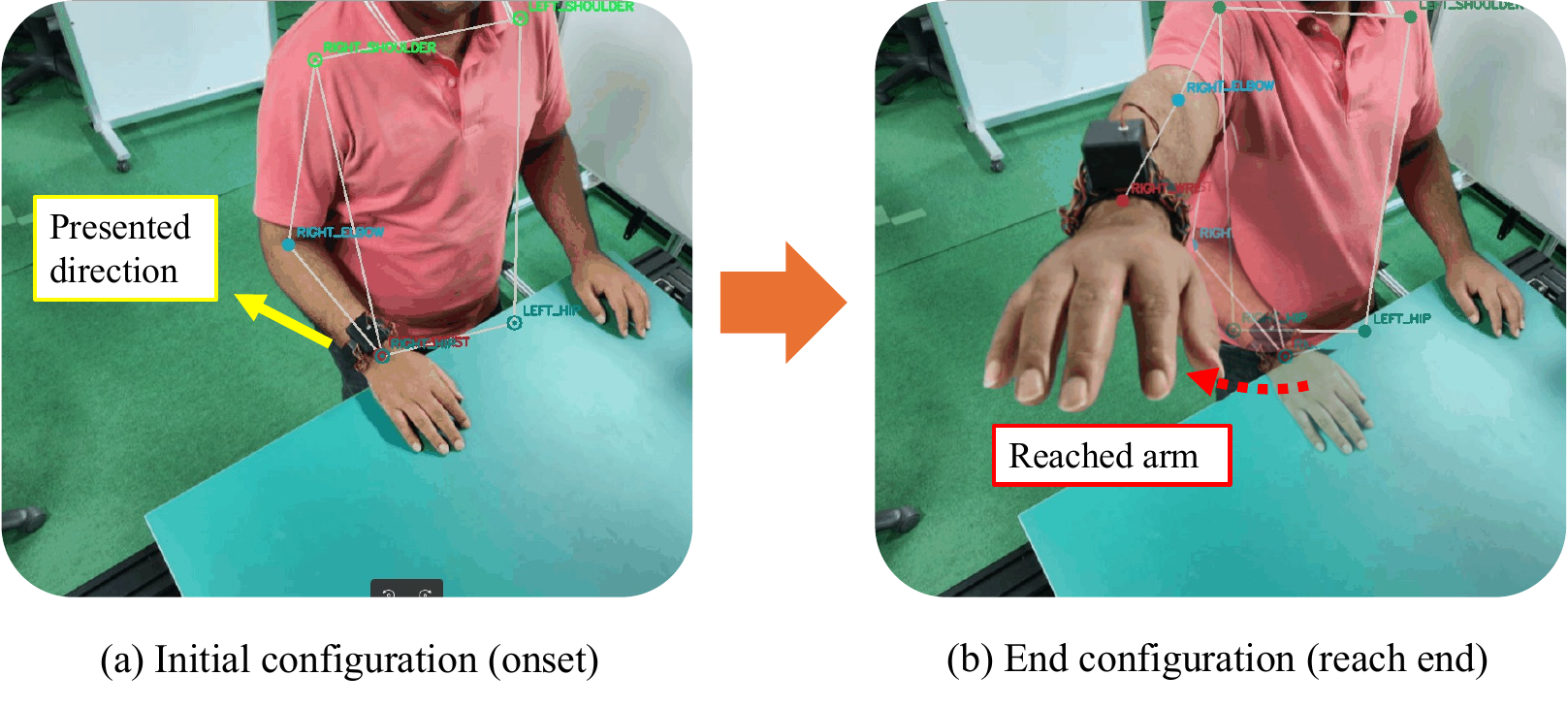}
    \caption{Task performed by participants. (a) Resting position (initial state), where participants were asked to rest their hands on the tabletop. (b) Reach-end position (end state), where participants naturally stop their reach.}
    \label{fig:protocol}
\end{figure}

\begin{enumerate}
    \item The participant rested their right arm in a neutral position on the tabletop (Fig.~\ref{fig:protocol}a).
    \item A vibrotactile cue indicating the reaching direction was displayed on the forearm.
    \item The participant performed a no-target reach in the perceived direction and was asked to stop naturally (Fig.~\ref{fig:protocol}b).
    \item Measurements were recorded for 4.5 seconds from cue onset.
\end{enumerate}

Trials with an incomplete reach (exceeding 4.5~s) or a corrupted depth signal (resulting in failed joint position extraction) were excluded, yielding a total dataset of 247 trials. From each participant's surviving trials, five trials spatially distributed across the presented directions were selected as demonstration trials for DMP training, global weight coefficient optimization, and pacing parameter estimation ($\hat{T}$, $\hat{V}_\mathrm{peak}$). The remaining 202 trials were used as test data. 

\subsection{3D Joint Extraction}
Right-arm joint positions (shoulder, elbow, wrist) were extracted from RGB-D recordings by applying YOLO11x-Pose~\cite{jocher2023ultralytics} to each color frame for 2D keypoint detection, recovering depth via a
multi-pass strategy (nearby valid pixel search, ray-sphere intersection from anatomical link lengths, and temporal interpolation as successive fallbacks), and transforming the resulting 3D positions into a
shoulder-centered reference frame. For evaluation, only frames whose depth was resolved by direct pixel lookup were retained, ensuring that model performance is assessed against measured rather than inferred joint positions.

\subsection{Ground Truth Extraction}
All joint coordinates were smoothed with a zero-phase 2nd-order Butterworth low-pass filter (2.0~Hz cutoff). Reach onset was detected as the first frame where wrist speed exceeded 0.15~m/s, backed up by 0.3~s to capture initial acceleration. Reach-end was identified by locating the first speed peak above 1.3$\times$ the mean speed, then the first subsequent frame where speed dropped below 0.11~m/s, plus a 0.2~s buffer.

The GT reaching direction $\theta$ was extracted at 15\% of total wrist displacement from onset, measured in the local wrist joint frame. During evaluation, this measured direction is used as the model input rather than the presented cue direction. This choice is motivated by the observation that participants deviated from the cued direction by $19.6^\circ \pm 16.9^\circ$ on average. Since the goal is to assess model accuracy given a known direction, using the measured direction isolates model error from cuing error. A sensitivity analysis over 1--50\% confirmed that the extracted direction stabilizes above 8\%.

\subsection{Evaluation}
The model is evaluated under two conditions. In C1 (Oracle), the reaching duration $\hat{T}$ and speed amplitude $\hat{V}_\mathrm{peak}$ are taken from the GT trials, isolating the model's structural accuracy from parameter estimation error. In C2 (predictive), $\hat{T}$ is set to the optimized value and $\hat{V}_\mathrm{peak}$ is obtained via piecewise linear interpolation from the training set, reflecting the full feedforward pipeline. The optimal control problem was solved using CasADi/IPOPT with JIT compilation, with a mean solve time of $282 \pm 127$~ms. A minimum-jerk trajectory (MJT) baseline, also conditioned on reaching direction, serves as a comparison. Performance is quantified by reaching direction error (deg), endpoint error (m), wrist and elbow RMSE (m), speed RMSE (m/s), and speed correlation.

\section{Results}
\label{sec:results}

\begin{figure}[t]
    \centering
    \includegraphics[width=\linewidth]{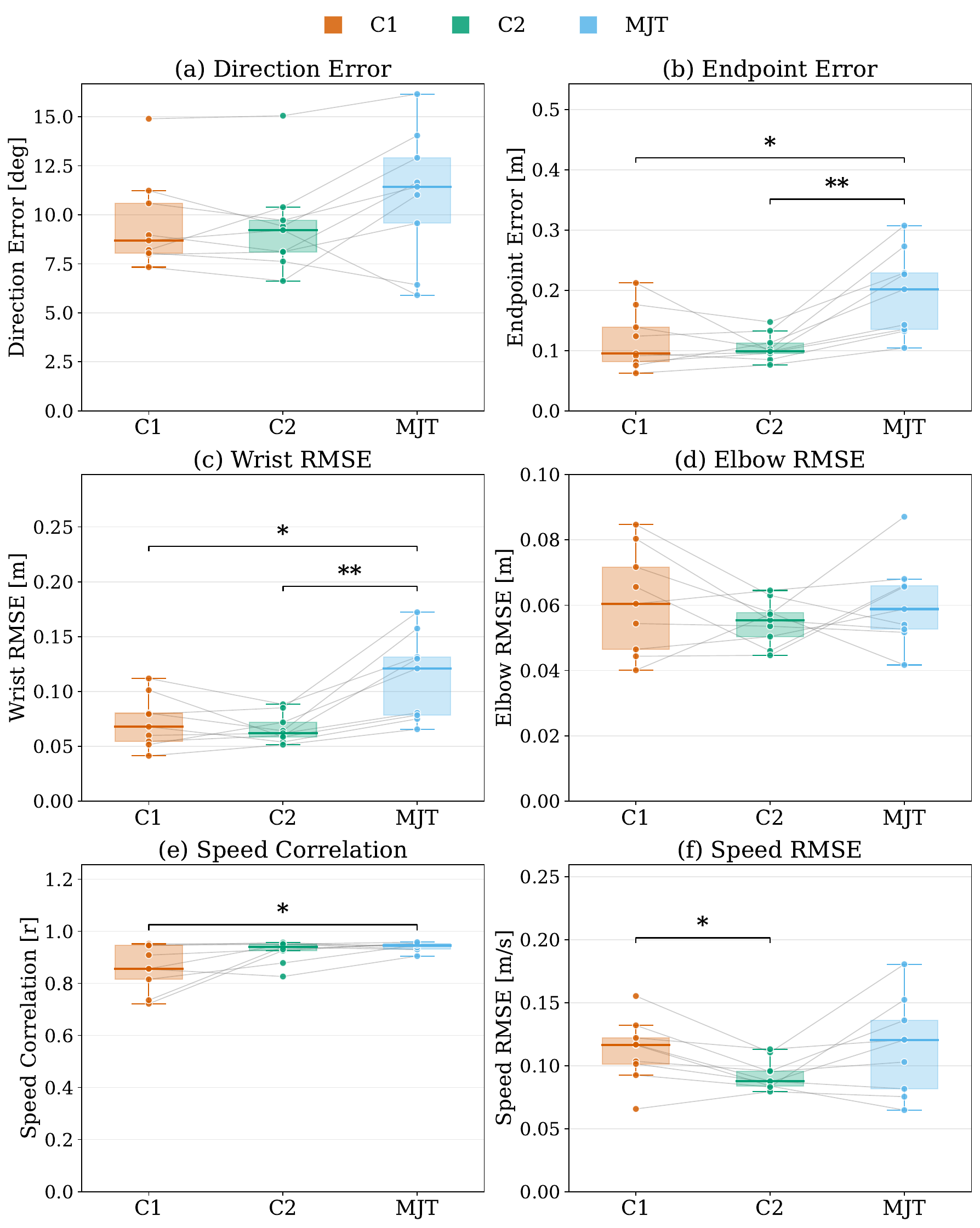}
    \caption{Paired comparison of C1, C2, and MJT across six evaluation metrics. Box plots show the median and interquartile range over participant-level means ($N = 9$). Pairwise $p$-values (paired $t$-test or Wilcoxon signed-rank, selected by Shapiro--Wilk normality test) are annotated above bracket pairs: * denotes $p < 0.05$, ** denotes $p < 0.01$. C2 significantly outperformed C1 on speed correlation and speed RMSE. C2 significantly outperformed MJT on endpoint error and wrist RMSE.}
    \label{fig:C1vsC2}
\end{figure}

\subsection{Model Structural Validation (C1)}
C1 validates the model accuracy under ideal conditions, where the pacing parameters $T_\mathrm{reach}$ and $V_\mathrm{peak}$ are taken from the GT. The model reproduces the initial reaching direction with a mean error of $9.3^\circ \pm 2.2^\circ$. The mean RMSEs of the wrist and elbow trajectories are $0.069 \pm 0.020$~m and $0.057 \pm 0.011$~m, respectively. The endpoint error is $0.101 \pm 0.031$~m. For speed tracking, the model achieves a speed RMSE of $0.12 \pm 0.04$~m/s and a mean correlation of $0.84 \pm 0.10$. The moderate speed correlation is discussed in
Section~\ref{sec:speed tracking}.

\begin{figure}
    \centering
    \includegraphics[width=\linewidth]{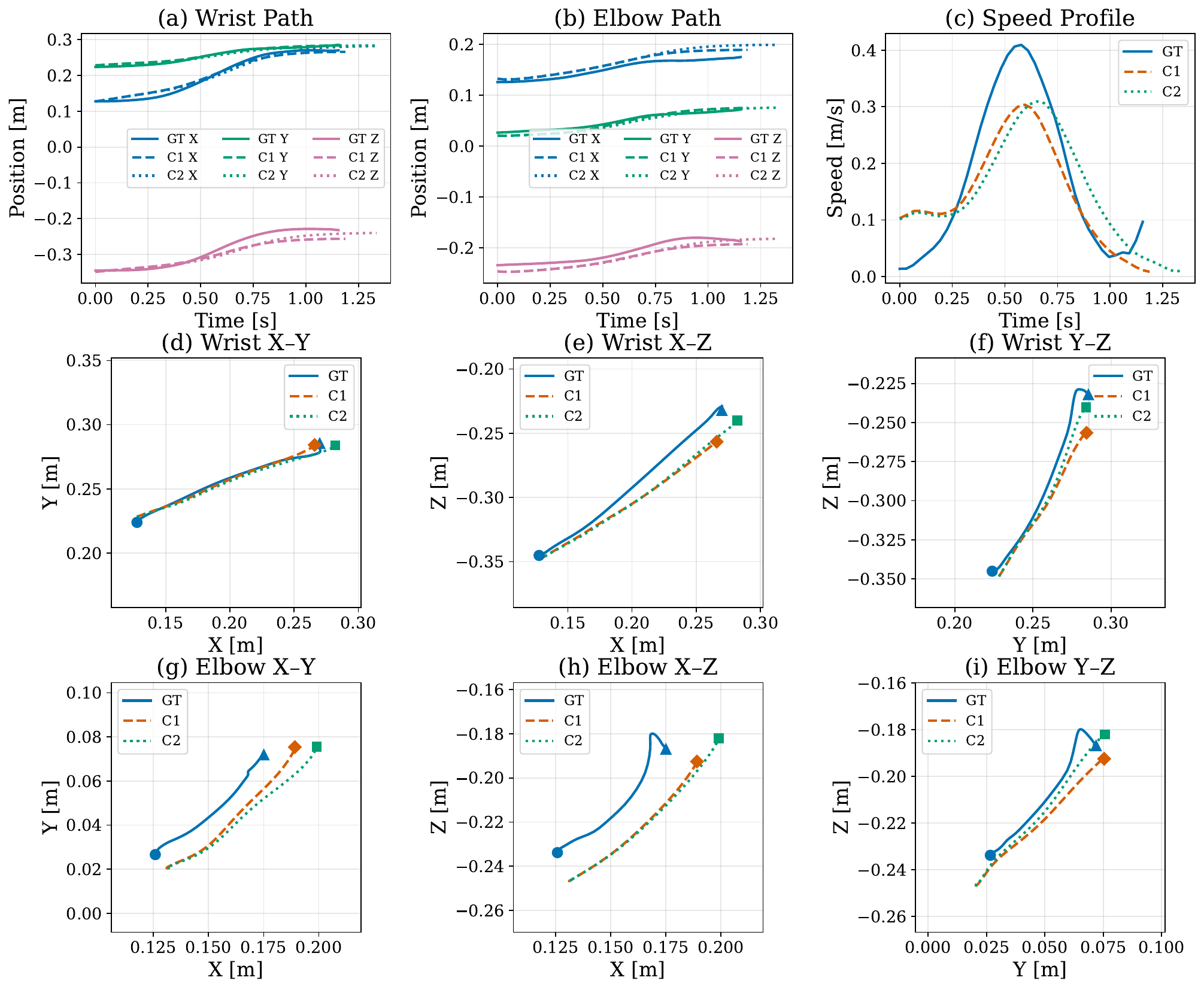}
    \caption{Best-case (MP2, Trial 25). C1 vs C2: Endpoint error, 0.026~m vs 0.015~m; wrist RMSE, 0.022~m vs 0.018~m; elbow RMSE, 0.019~m vs 0.021~m; speed RMSE, 0.065~m/s vs 0.078~m/s. GT (solid), C1 (dashed), and C2 (dotted) are shown. (a–b) Wrist and elbow Cartesian position components over time. (c) Wrist speed profile. (d–f) Wrist trajectory projections in the X–Y, X–Z, and Y–Z planes. (g–i) Elbow trajectory projections. Circle and triangle markers denote start and end positions for GT; diamond and square markers denote end positions for C1 and C2, respectively. Both models were able to produce trajectories similar to the GT, where C2 performed slightly better than C1 in terms of Endpoint error and wrist RMSE.}
    \label{fig:best trial}
\end{figure}

\begin{figure}
    \centering
    \includegraphics[width=\linewidth]{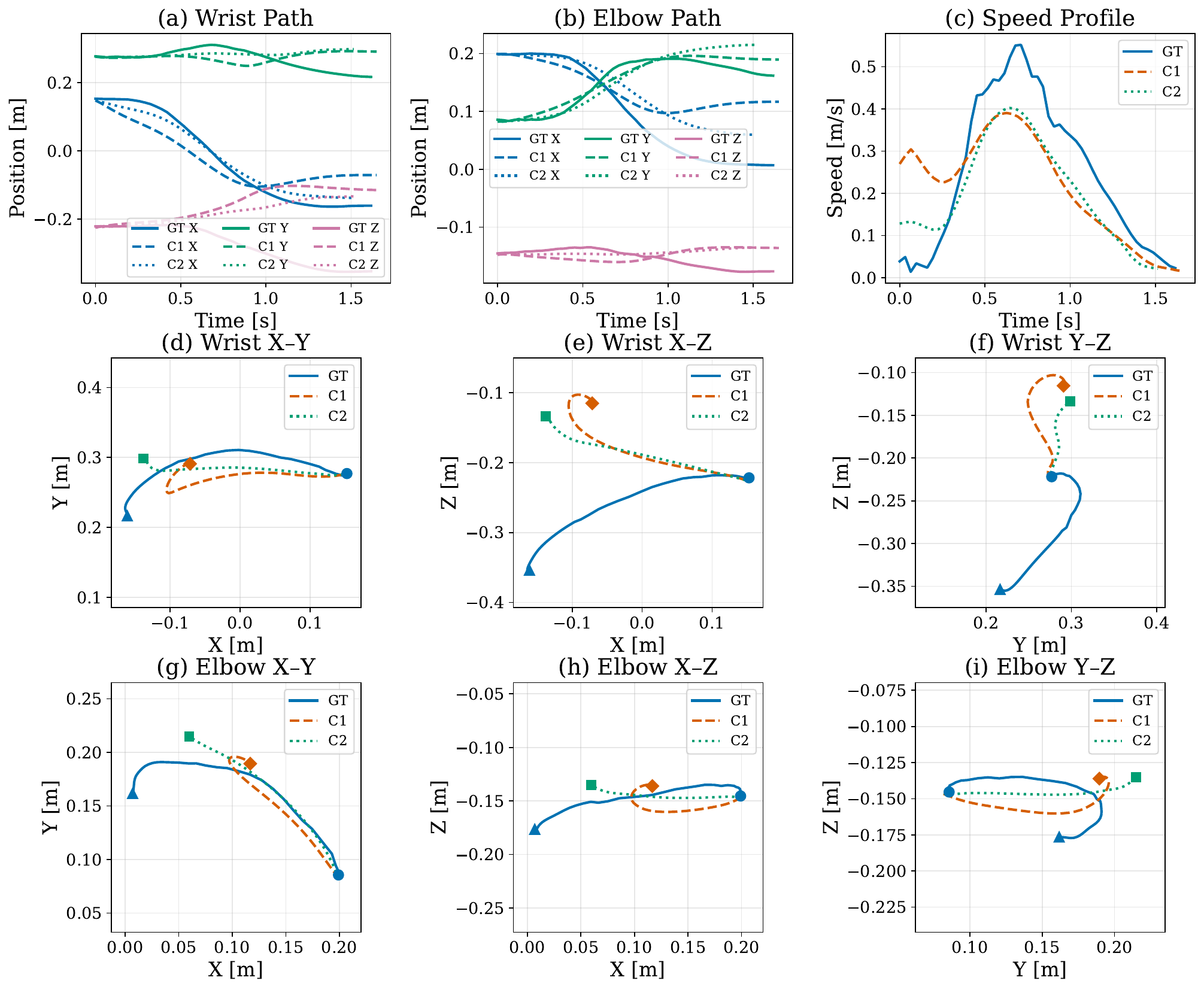}
    \caption{Worst-case (FP3, Trial 21). C1 vs C2: Endpoint error, 0.282~m vs 0.236~m; wrist RMSE, 0.184~m vs 0.139~m; elbow RMSE, 0.077~m vs 0.051~m; speed RMSE, 0.101~m/s vs 0.089~m/s. GT (solid), C1 (dashed), and C2 (dotted) are shown. (a–b) Wrist and elbow Cartesian position components over time. (c) Wrist speed profile. (d–f) Wrist trajectory projections in the X–Y, X–Z, and Y–Z planes. (g–i) Elbow trajectory projections. Circle and triangle markers denote start and end positions for GT; diamond and square markers denote end positions for C1 and C2, respectively. The model captures the overall reaching direction and bell-shaped speed profile (speed correlation C1: 0.84, C2: 0.95) but underestimates the reach extent and curvature, producing a shorter trajectory and diverted endpoint in both wrist and elbow paths.}
    \label{fig:worst trial}
\end{figure}

\subsection{Pacing parameters are estimable from five demonstrations}
\label{sec:c2}
In the predictive condition (C2), $T_\mathrm{reach}$ and $V_\mathrm{peak}$ must be estimated before movement begins. These values are estimated from the five demonstration trials, keeping the direction identical to C1.

\begin{table*}[t]
    \centering
    \caption{Within-participant $T_\mathrm{reach}$ and $V_\mathrm{peak}$ variability, direction–parameter correlation ($R$, $R^2$) and residual coefficient of variation}
    \label{tab:cv pacing}
    \begin{tabular}{lc |ccccc|ccccc}
     \toprule
     & & \multicolumn{5}{c}{$T_\mathrm{reach}$}& \multicolumn{5}{c}{$V_\mathrm{peak}$}\\
   \midrule
    PID & N & mean$\pm$std (s) & CV (\%) & R & $R^2$ & resid. CV (\%)  & mean$\pm$std (m/s) & CV (\%) & R & $R^2$ & resid. CV (\%) \\
    \midrule
    FP1 & 29 & $1.46 \pm 0.06$ &4.1 & $+0.300$ & 0.090 & 3.9 & $0.48 \pm 0.04$ & 8.8 & $+0.297$ & 0.089 & 8.4\\
    FP2 & 30 & $1.54 \pm 0.17$ &11.0 & $+0.055$ & 0.003 & 11.0 & $0.39 \pm 0.09$ & 24.4 & $-0.530$ & 0.281 & 20.7\\
    FP3 & 30 & $1.50 \pm 0.10$ &6.3  & $+0.522$ & 0.273 & 5.4 & $0.55 \pm 0.10$ & 18.3 & $+0.433$ & 0.188 & 16.5\\
    FP4 & 25 & $1.51 \pm 0.17$ &11.5 & $+0.301$ & 0.090 & 11.0 & $0.72 \pm 0.20$ & 27.9 & $+0.356$ & 0.127 & 26.1\\
    MP2 & 27 & $1.28 \pm 0.12$ &9.4 & $+0.656$ & 0.430 & 7.1 & $0.74 \pm 0.21$ & 29.3 & $+0.897$ & 0.805 & 13.0\\
    MP3 & 26 & $1.59 \pm 0.15$ &9.6 & $+0.516$ & 0.266 & 8.2 & $0.66 \pm 0.10$ & 15.8 & $-0.018$ & 0.000 & 15.8\\
    MP4 & 24 & $1.67 \pm 0.32$ &19.6 & $+0.749$ & 0.562 & 13.0 & $0.49 \pm 0.15$ & 32.2 & $+0.673$ & 0.453 & 23.8\\
    MP5 & 30 & $1.34 \pm 0.11$ &8.3 & $+0.571$ & 0.326 & 6.8 & $0.52 \pm 0.13$ & 25.5 & $+0.275$ & 0.076 & 24.5\\
    MP6 & 29 & $1.68 \pm 0.09$ &5.6 & $-0.119$ & 0.014 & 5.5 & $0.72 \pm 0.15$ & 20.8 & $-0.019$ & 0.00 & 20.8\\
    \midrule
    \textbf{Median} & & & \textbf{9.4 } & & & \textbf{7.1} & & \textbf{24.4}& & & \textbf{20.7}\\
    \bottomrule
    \end{tabular}
\end{table*}

\subsubsection{Reaching duration is approximately isochronous}
From the measured dataset, the reaching duration ($T_\mathrm{reach}$) is approximately isochronous across directions for most participants. Table~\ref{tab:cv pacing} ($T_\mathrm{reach}$) reports the within-participant coefficient of variation (CV) of $T_\mathrm{reach}$ computed from all trials (including the five demos). The median CV is 9.4\%, ranging from 4.1\% to 19.6\%. Six of nine participants had CV below 10\%, and the three exceeding 10\% are FP2 (11.0\%), FP4 (11.5\%), and MP4
(19.6\%). Although direction explains some $T_\mathrm{reach}$ variance for certain participants ($R^2$ up to 0.562), the residual CV after removing the direction trends remains small (median 7.1\%), indicating that the unexplained variation can be absorbed by a single scalar estimate.

\subsubsection{Amplitude of reaching speed is direction-dependent}
In contrast, $V_\mathrm{peak}$ shows high within-participant variability. Table~\ref{tab:cv pacing} ($V_\mathrm{peak}$) reports the CV. The median CV is 24.4\% (range: 8.8--32.2\%), 2.6$\times$ higher than the $T_\mathrm{reach}$ CV. The measured dataset confirms a modest positive displacement--velocity correlation (repeated-measures $r = 0.292$, $p < 0.001$). Even after removing trends, the residual CV remains high (median 20.7\%), nearly three times the $T_\mathrm{reach}$ residual, confirming that modeling the direction dependence of $V_\mathrm{peak}$ can
capture meaningful variance that a single scalar might miss.

\subsubsection{C1 vs C2 comparison}
\label{sec:c1vsc2}
C2 achieves a direction error of $9.4^\circ \pm 2.4^\circ$, endpoint error of $0.105 \pm 0.023$~m, wrist RMSE of $0.066 \pm 0.013$~m, elbow RMSE of $0.055 \pm 0.007$~m,
speed RMSE of $0.093 \pm 0.012$~m/s, and speed correlation of $0.923 \pm 0.043$.

Fig.~\ref{fig:C1vsC2} shows the paired comparison of C1, C2, and MJT across the six evaluation metrics. For each metric, normality of the paired differences was assessed using the Shapiro-Wilk test ($\alpha=0.05$). Metrics satisfying normality were compared with a paired $t$-test; otherwise, the Wilcoxon signed-rank test was used. The spatial metrics show no significant difference between C1 and C2 ($t$-test, $N = 9$; direction error $t=-0.08,\ p = 0.937$; endpoint error $t=-0.59,\ p = 0.571$; wrist RMSE $t=0.56,\ p = 0.589$; elbow RMSE $t=0.55,\ p = 0.596$). However, C2 significantly improved over C1 in speed correlation (Wilcoxon, $W=4,\ p = 0.027$, Cohen's $d = -0.80$; 8/9 participants favored C2) and speed RMSE ($t$-test, $t=2.42,\ p = 0.042$, Cohen's $d = 0.81$; 8/9 participants favored C2). 

Fig.~\ref{fig:best trial} and Fig.~\ref{fig:worst trial} show the best-case and worst-case trajectories for C1 and C2 against the GT, respectively, bracketing the range of model performance. In the best case (MP2, Trial~25), both C1 and C2 closely track the GT wrist and elbow paths across all three axes, with the speed profile well reproduced in shape and amplitude (Fig.~\ref{fig:best trial}a--c). In the worst case (FP3, Trial~21), the model captures the overall reaching direction and the
bell-shaped speed profile (speed correlation C1: 0.84, C2: 0.95), but underestimates the reach extent, producing a shorter trajectory and a diverted endpoint in both the wrist and elbow paths (Fig.~\ref{fig:worst trial}d--i).

\subsection{Comparison with Minimum Jerk Trajectory (C2 vs MJT)}
Few existing trajectory models accept direction as input without requiring a target position or a large training set, and a data-driven approach is infeasible with only five demonstrations per participant. We therefore adopt the minimum jerk trajectory (MJT) model~\cite{flash1985coordination} as a baseline, since its endpoint can be derived from direction and the estimated parameters $\hat{T}$, $\hat{V}_\mathrm{peak}$.
  
MJT achieves a direction error of $11.0^\circ \pm 3.3^\circ$, endpoint error of $0.195 \pm 0.070$~m, wrist RMSE of $0.112 \pm 0.039$~m, elbow RMSE of $0.061 \pm 0.013$~m, speed RMSE of $0.115 \pm 0.038$~m/s, and speed correlation of $0.940 \pm 0.017$.

In Fig.~\ref{fig:C1vsC2}, it shows that C2 significantly outperformed MJT on endpoint error (Wilcoxon, $W=0,\ p = 0.004$), reducing it by 45.9\%. MJT overestimated the reach distance in 200 of 202 test trials (99\%), with a mean signed distance error of $+0.136 \pm 0.103$~m over actual reach distances of $0.346 \pm 0.092$~m. Wrist RMSE was also significantly lower (Wilcoxon, $W = 0$, $p = 0.004$), with a 41.1\% reduction. Elbow RMSE was lower by 9.7\% ($0.055$~m vs.\ $0.061$~m) but did not reach significance ($t$-test, $t=-1.16,\ p = 0.279$). Direction error shows no significant difference ($t$-test, $t=-1.95,\ p = 0.087$). Speed correlation ($t$-test, $t=-1.38,\ p = 0.205$) and speed RMSE (Wilcoxon, $W=8,\ p = 0.098$) were also not significantly different.

\section{Discussion}
\label{sec:discussion}

\subsection{Evaluation of the Proposed Framework}
\label{sec:eval}
The proposed model predicts joint-level trajectories from direction alone, without requiring a target position~\cite{flash1985coordination, uno1989formation, haninger2025planning}, partial trajectory observation~\cite{mainprice2016goal, luo2018unsupervised, Lockwood2023GP, Lang2017Handover}, or large training sets~\cite{luo2018unsupervised, Lockwood2023GP}, while producing shoulder, elbow, and wrist paths that existing handover predictors do not address~\cite{mainprice2016goal, luo2018unsupervised, Lockwood2023GP, Lang2017Handover}. This is enabled by the direction-dependent CBT reformulation and the DMP-coupled pacing cost, which together remove endpoint dependence and encode person-specific speed structure from only five demonstrations. The result builds on the observation that human hand paths are approximately straight~\cite{morasso1981spatial}, which the present dataset confirms with a path-to-straight-line ratio of $1.098 \pm 0.060$. However, the worst-case analysis (Fig.~\ref{fig:worst trial}) reveals that when trajectories curve away from the initial heading, prediction accuracy degrades, describing a boundary condition of the
straight-path approximation. The primary failure modes observed in the worst case are reach distance estimation, which depends on the accuracy of the pacing parameters, and trajectory curvature. The model assumes an approximately straight path along the initial direction, so when the GT trajectory curves away from the early heading, the predicted endpoint diverges from the actual one.

The CBT framework has been applied to reaching with position-dependent reward~\cite{peternel2017unifying}, and human-robot co-manipulation~\cite{haninger2025planning}. The present work replaces the position-dependent reward with a direction-dependent benefit term, removing the need for endpoint knowledge. The model reproduces the bell-shaped speed profile ($r = 0.92$) and approximately straight trajectories consistent with the optimality principles in~\cite{flash1985coordination} and~\cite{peternel2017unifying}, suggesting that the CBT framework generalizes to direction-conditioned prediction. The phase-gated pacing cost, which couples a learned DMP to the optimal controller, is a new mechanism not present in prior CBT formulations~\cite{peternel2017unifying, haninger2025planning}.

The near-constant reaching duration (median CV 9.4\%) and the high directional variability of peak speed (median CV 24.4\%) are consistent with the isochrony principle, whereby movement duration remains approximately constant while speed scales with amplitude~\cite{Freund1978, flash1985coordination}. Since the reachable displacement in no-target reaching varies with direction due to biomechanical workspace limits, and peak velocity scales with displacement~\cite{Gordon1994Accuracy}, $V_\mathrm{peak}$ is inherently direction-dependent while duration is not. These findings validate the modeling choice of estimating $\hat{T}$ as a single scalar while interpolating $\hat{V}_\mathrm{peak}$ from direction.

\subsection{Effect of Temporal Regime on Speed Tracking}
\label{sec:speed tracking}
C2 (estimated $\hat{T}$ and interpolated $\hat{V}_\mathrm{peak}$) consistently outperforms C1 (GT $T_\mathrm{reach}$ and $V_\mathrm{peak}$) in speed correlation (Wilcoxon, $p = 0.027$) and speed RMSE ($t$-test, $p = 0.042$). This is counterintuitive, as one would expect oracle timing to improve speed tracking. The explanation lies in a structural incompatibility between per-trial timing and weight calibration. In C1, each trial uses its own GT duration, producing a different timestep $\Delta t = T_\mathrm{reach}/H$. As a result, no single ($w_1,\ w_3$) pair is optimal across trials, and calibration yields conservative pacing weights (median $w_3/w_1 = 0.93$). In C2, the shared $\hat{T}$ ensures that calibration and every test trial operate at the same timestep, allowing the optimizer to increase pacing emphasis (median $w_3/w_1 = 1.89$). The change in weight ratio is positively associated with improved speed correlation (repeated-measures $r = 0.512$, $p < 0.001$), while $T_\mathrm{reach}$ variability itself does not predict the C2 advantage (Spearman $\rho = -0.20$, $p = 0.61$), confirming that the effect is structural. C2 eliminates this tension by fixing the temporal regime, a trade-off that proves favorable for
speed-shape accuracy.

\subsection{Why the Proposed Model Outperforms Minimum Jerk}
\label{sec:why outperform}
The primary advantage of the proposed method over MJT lies in reach distance estimation. MJT computes endpoint displacement as $D_\mathrm{est.} = V_\mathrm{peak} \cdot T_\mathrm{reach}/1.875$, the exact integral of a symmetric fifth-order polynomial. However, real human speed profiles are asymmetric, with shorter acceleration and extended low-speed deceleration~\cite{Nagasaki1989Asymmetric,
Meyer1988Optimality}, so that actual displacement amounts to only 72\% of the MJT prediction on average. This causes MJT to systematically overshoot, explaining the large endpoint error gap. The advantage is not explained by path curvature, as the GT path-to-straight-line ratio is only $1.098 \pm 0.060$ and does not correlate with the MJT penalty (Spearman $\rho = -0.025$, $p = 0.52$).

The proposed method avoids this overestimation through two mechanisms. The DMP learns the participant-specific speed profile shape from five demonstrations, whose integral implicitly encodes the correct reach distance without relying on the symmetric bell assumption. The arm dynamics and effort cost act as a physics-based regularizer that naturally limits extension, whereas MJT's per-timestep inverse kinematics imposes no such constraint. Accordingly, the two methods perform comparably on distance-insensitive metrics such as elbow RMSE and speed correlation.

\subsection{Model Accuracy in the Context of Handover}
\label{sec:handover context}
The prediction accuracy is assessed in the context of robot-to-human handover, where the robot must anticipate the human's reaching endpoint, trajectory, and arrival time to respond fluently. In the intended deployment, the human initiates reaching when the handover intention is detected from the robot. The prediction during this early phase determines where the robot should position itself, after which reactive control handles the final approach.

C2 achieves an endpoint error of $0.105 \pm 0.023$~m over mean reach distances of approximately 0.25--0.35~m. While this exceeds human within-subject motor variability ($\sim$0.02--0.04~m SD)~\cite{Gordon1994Accuracy, vanBeers2004Execution}, it falls within the spatial tolerance of typical handover interactions, where the approach phase requires coarse positioning rather than millimeter precision~\cite{Ortenzi2021ObjectHandovers}. The trajectory-level accuracy provides a continuously updated spatial prior that reactive correction can refine during approach. Temporal accuracy is also favorable. The predicted duration deviates from GT by $113 \pm 58$~ms (median 85~ms, $\approx$7.3\% of mean reach duration), with negligible systematic bias ($+12$~ms), well within the $\sim$500~ms transfer phase~\cite{Mason2005Grip}. The speed profile correlation ($r = 0.92 \pm 0.04$) further indicates that the deceleration phase critical for object-transfer timing is reproduced accurately.

\subsection{Limitations}
The dynamics are linearized at the rest configuration, a deliberate trade-off for computational speed (mean $\sim$282~ms) that reduces accuracy for large-amplitude reaches where joint excursions deviate
substantially from the linearization point. Using time-variant dynamics would require solving a nonlinear problem with a 10-dimensional state across $H$ timesteps, undermining real-time feasibility.

The direction parameterization is tied to the specific vibrotactile cue presentation used in this study, including the device configuration and the pulsating signal pattern. Prior work has shown that both the signal design and the stimulated location on the forearm influence the resulting behavioral response~\cite{Zaffir2025WHC}, and the trajectories and model parameters obtained here may differ if a different direction presentation method were used. The measured reaching direction used as model input approximates the early kinematic estimate intended for deployment, but a real-time estimate would be subject to additional noise not captured here. Even so, a residual direction error of $9.4^\circ \pm 2.4^\circ$ persists, attributable to arm model approximation and initial state fit.

The participant sample size is small ($N=9$) with a narrow anthropometric range (44-88~kg, 1.50-1.68~m). Generalization to broader populations remains untested. Finally, all results are from offline optimization against recorded data. The model has not been validated in a physical handover, leaving open questions about end-to-end latency, the robot's influence on reaching behavior, and differences between responding to vibrotactile cues versus an approaching robot.

\subsection{Future work}
The most immediate next step is closed-loop validation in a physical human-robot handover, testing whether predictions remain accurate when the robot moves. This also requires validating direction estimation from early kinematics, as the actual reaching direction chosen by the person may not coincide with the direction toward the robot.

A second direction is relaxing the linearization. A time-variant or iteratively re-linearized formulation, potentially including gravity, could reduce direction-dependent asymmetries on large reaches, provided
computation stays within the real-time budget. Extending the arm model to include wrist orientation would additionally support grasp planning.

Finally, the current evaluation starts from a fixed resting posture. Real handovers often interrupt ongoing activity, where initial posture, velocity, and divided attention may all alter the trajectory. Testing the model from non-resting, task-engaged states is an important step toward deployment.

\section{Conclusion}
\label{sec:conclusion}
This work established that reaching direction is a sufficient input for predicting joint-level human reaching trajectories, without requiring a known target position or large training datasets. The key insight is that the cost-benefit trade-off framework generalizes to direction-conditioned prediction when the position-dependent reward is replaced with a direction-dependent benefit term and coupled with a learned speed primitive. The isochrony of reaching duration and the direction-dependence of peak speed enable the full prediction pipeline to be calibrated from only five demonstrations per person. The 46\% reduction in endpoint error over a minimum jerk baseline demonstrates that capturing individual speed-profile asymmetry and enforcing physics-based effort constraints yields substantially better reach distance estimates than assuming a symmetric speed profile. Together with a prediction latency compatible with real-time operation, these findings indicate that direction-conditioned, low-data trajectory prediction is a viable basis for proactive robot motion planning in object handover.

\section{Acknowledgment}
This work was supported by JST SPRING, Grant Number JPMJSP2140 (NAIST Granite Program). A generative AI tool was used to assist with grammar correction, sentence flow refinement, and identification of redundancy across all sections of this manuscript. All technical content, analysis, and conclusions are the work of the authors.

\bibliographystyle{IEEEtran}
\bibliography{references}

\vfill

\end{document}